\pdfoutput=1
\documentclass[lettersize,journal]{IEEEtran}
\usepackage{amsmath,amsfonts,amssymb}
\usepackage{algorithmic}
\usepackage{algorithm}
\usepackage{array}
\usepackage[caption=false,font=normalsize,labelfont=sf,textfont=sf]{subfig}
\usepackage{textcomp}
\IfFileExists{stfloats.sty}{\usepackage{stfloats}}{}  
\usepackage{url}
\usepackage{verbatim}
\usepackage{graphicx}
\usepackage{cite}
\usepackage{booktabs}
\usepackage{multirow}
\usepackage{xcolor}
\usepackage{orcidlink}
\usepackage{tikz}
\usetikzlibrary{arrows.meta,positioning,fit,calc,shapes.geometric}
\makeatletter\AtBeginDocument{\@ifpackageloaded{hyperref}{\hypersetup{hidelinks}}{}}\makeatother
\newtheorem{proposition}{Proposition}

\newcommand{\ours}{GaussLM}
\newcommand{\vect}[1]{\mathbf{#1}}

\begin{document}

\title{\ours: Real-Time 2D Gaussian Image Fitting by Learned Levenberg--Marquardt Steps on Exact Per-Gaussian Curvature}

\author{\v{S}imon~Tibensk\'{y}\,\orcidlink{0009-0002-2417-2811},
        Marek~Van\v{c}o\,\orcidlink{0000-0003-3929-0183},
        Gregor~Rozinaj\,\orcidlink{0000-0001-7554-4748},
        Ivan~Min\'{a}rik\,\orcidlink{0000-0002-7973-0123},
        and~J\'{a}n~Fridrich\,\orcidlink{0009-0006-4167-1646}%
\thanks{This work has been submitted to the IEEE for possible publication. Copyright may be transferred without
notice, after which this version may no longer be accessible.}%
\thanks{This work was supported in part by the Faculty of Electrical Engineering and Information Technology of the
Slovak University of Technology in Bratislava, Slovakia, under Contract FEI-VZ-PIT-2025-05; in part by the project
``ESG AI Agent within an Orchestrated Multi-Agent AI Architecture for ESG Reporting'' (Project ID 401101D024) under
Call PSK-MH-011-2024-DV-EFRR; and in part by the project ``Research, Development, Testing and Validation of the
Integration of AI-Driven 5G/6G with Edge Computing for Ultra-Low-Latency, Reliable and Secure Communication Systems
with Potential Applications in Industry, Transport and Healthcare'' (Project ID NFP401101C689) under Call
PSK-MSVVM-020-2024-DV-EFRR. \emph{(Corresponding author: \v{S}imon Tibensk\'{y}.)}}%
\thanks{The authors are with the Institute of Multimedia Information and Communication Technologies, Faculty of
Electrical Engineering and Information Technology, Slovak University of Technology in Bratislava, 812~19 Bratislava,
Slovakia (e-mail: simon.tibensky@stuba.sk).}}

\markboth{Manuscript submitted to IEEE Transactions on Image Processing}%
{Tibensk\'{y} \MakeLowercase{\textit{et al.}}: \ours: Real-Time 2D Gaussian Image Fitting by Learned Levenberg--Marquardt}

\maketitle

\begin{abstract}
Explicit 2D Gaussian representations render images at thousands of frames per second, but fitting them to a new image
still takes from a second to minutes of first-order optimization, and the fast feed-forward alternatives cannot trade
more time for more quality. We present \ours, a fitting method that reaches high fidelity within the frame time of
live video. With the normalized top-$K$ rasterizer every Gaussian touches only a few hundred pixels, so the
$8\times8$ Gauss--Newton block of each Gaussian can be assembled exactly in a single pass over the image. \ours{}
solves a damped system per Gaussian, corrects the overshoot of this block-Jacobi step on overlapping Gaussians by their
pixel ownership, and lets a 47.6k-parameter network shared by all Gaussians correct the damping and step length of
each of them. Once per fit, the Gaussians that cover the least image are moved to the largest errors. With 30k
Gaussians on one RTX~4090, \ours{} fits a $768\times512$ Kodak image to 31.8~dB in 8.3~ms, 35.6~dB in 16.7~ms, and
38.0~dB in 33.3~ms, 5.3~dB above Adam with the same rasterizer, initialization, and gradient kernel. On three test sets
it is 12.4 to 16.6~dB above the strongest iterative baseline in the same 33~ms, and in 17~ms it exceeds that
baseline's one-second result by 3.7 to 5.4~dB. Given more steps, it keeps improving and reaches in 0.25~s the quality
that Adam reaches in 1.8~s.
\end{abstract}


\section{Introduction}
\label{sec:intro}

\IEEEPARstart{E}{xplicit} 2D Gaussian representations describe an image by a few tens of thousands of anisotropic
Gaussians with positions, shapes, and colors~\cite{zhang2024gaussianimage,zhang2025imagegs}. They render at hundreds
to thousands of frames per second, can be edited and compressed, and give downstream processing direct access to
image structure. Rendering is fast; \emph{fitting} is not. Fitting a new image by gradient descent takes hundreds to
thousands of Adam iterations, which is from a second to minutes per image, and this cost has kept Gaussian image
representations out of every application in which images arrive continuously, such as live video, interactive
editing, and streaming.

\begin{figure*}[!t]
\centering
\includegraphics[width=\textwidth]{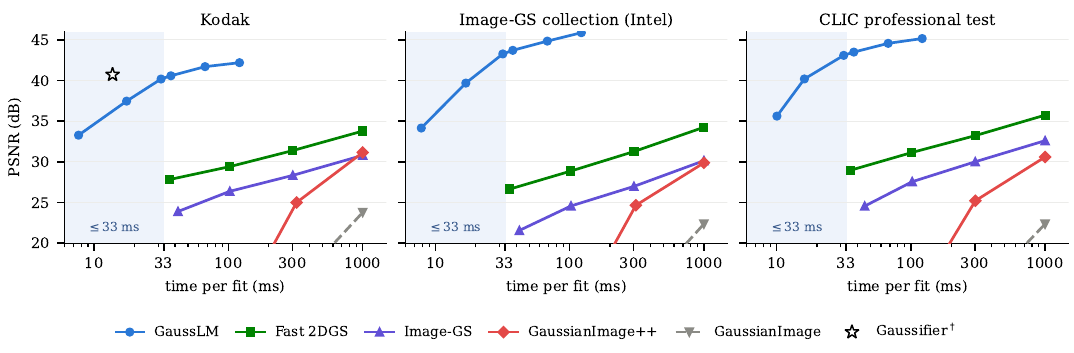}
\caption{Fitting quality against time with 30k Gaussians on $512\times512$ crops of three test sets, all methods run
by one benchmark harness on an RTX~4090 (Table~\ref{tab:baselines}). The shaded region is the frame time of 30~fps
video. Each baseline stops after the first update beyond its budget and is timed without its initialization;
\ours{} is timed including initialization and shown at a fixed number of steps
(\ours: 2, 5, 13, 16, 32, and 64). Points below 20~dB are outside the plot. $^\dagger$Published result of
Gaussifier~\cite{zhou2026gaussifier} with an adaptive budget of about 43k Gaussians on an RTX~5090, not measured by
us.}
\label{fig:tradeoff}
\end{figure*}

Two directions have attacked the fitting cost. Feed-forward and prior-based methods train a network on many images to
predict the Gaussians, possibly followed by a few refinement passes~\cite{wang2026fast2dgs,zeng2025instant,
zeng2026air,zhou2026gaussifier}. The most recent of them predict a good fit within milliseconds, but they need large
training sets and hundreds of GPU-hours, their quality is fixed by the network, and they cannot trade more time for
more quality without falling back to slow first-order optimization. Per-image optimization keeps the fit iterative
and uses the rendering gradient at every step, but first-order updates, hand-designed or
learned~\cite{andrychowicz2016learning,lei2025leopgs}, have to infer the local curvature of a badly conditioned problem
from gradients alone and therefore need many steps.

We observe that this curvature is available cheaply and exactly. Fitting is a nonlinear least-squares problem, and
with the normalized top-$K$ rasterizer of Image-GS~\cite{zhang2025imagegs} every Gaussian influences only the few
hundred pixels of its support. The $8\times8$ Gauss--Newton block of each Gaussian, coupling its position, shape,
rotation, and color, can therefore be assembled exactly in a single pass over the image, at roughly the cost of one
gradient evaluation. Solving the damped $8\times8$ system of every Gaussian gives a Levenberg--Marquardt
step~\cite{levenberg1944,marquardt1963} that is far more informative than a gradient step. What remains is to decide,
for tens of thousands of Gaussians whose blocks ignore their neighbors, how much to trust each block. This is where
learning pays off: a small network that sees each Gaussian's block, residual, and neighborhood predicts its damping and
step lengths.

We present \ours, a real-time fitting method for 2D Gaussian images built on this idea. Our contributions are:
\begin{itemize}
\item An exact per-Gaussian Gauss--Newton block for the normalized top-$K$ rasterizer, computed in one pixel pass and a
per-Gaussian reduction without atomic operations, and a block Levenberg--Marquardt step whose overshoot on overlapping
Gaussians is corrected by pixel ownership, a scaling that is exact in a model case (Proposition~\ref{prop:ownership}).
Without any training, this analytic LM is already 3.5 to 6.3~dB better than Adam with the same rasterizer and
initialization at 30 frames per second.
\item A learned Levenberg--Marquardt step: a 47.6k-parameter network shared by all Gaussians corrects the damping, the
step length of each parameter, and the step itself from scale-free features of the exact block. It is trained in
2.7~hours on 1358 images and serves every number of steps, image size, and Gaussian budget we tested.
\item A relocation of weak Gaussians inside the fit, which uses the coverage provided by the blocks to move the least
useful Gaussians to the largest errors once per fit, trained in the loop with the learned step.
\item A synchronization-free implementation in which a fit of 30k Gaussians at $768\times512$ takes 8.3~ms with two
steps and 33~ms with twelve, on a single RTX~4090.
\item An analysis of what the network learns: it supplies the nonlinearity that the ownership scaling lacks,
shortening the steps of heavily overlapped Gaussians and lengthening those of isolated ones, and it spreads the
damping over a range of more than an order of magnitude (Section~\ref{sec:analysis}).
\end{itemize}
At 30 frames per second, \ours{} reaches 37.95~dB on Kodak, 44.58~dB on the Image-GS collection, and 44.29~dB on CLIC
with 30k Gaussians, 5.3 to 9.4~dB above Adam on the same rasterizer and 12.4 to 16.6~dB above the best iterative
baseline given the same time (Fig.~\ref{fig:tradeoff}). Unlike feed-forward predictors, it keeps improving when given
more steps, and unlike first-order fitting, it reaches in a quarter of a second the quality of 1000 Adam iterations,
which take 1.8~s. The supplementary video (ancillary file of this arXiv entry) shows the fits on a slowed-down clock and on a stream of video frames, each
fitted from scratch within about one frame time.

\section{Related Work}
\label{sec:related}

\subsection{2D Gaussian Image Representations Fitted per Image}
GaussianImage~\cite{zhang2024gaussianimage} represents an image by 2D Gaussians with accumulated blending and fits
them by Adam, rendering at about a thousand frames per second; GaussianImage++~\cite{li2026gaussianimagepp} improves
its quality and compression. Image-GS~\cite{zhang2025imagegs} allocates Gaussians by the image gradient, adds them
progressively where the error is large, and renders each pixel from its $K$ strongest Gaussians with normalized
weights, the rasterizer that we use. LIG~\cite{zhu2025lig} and SGI~\cite{pan2026sgi} scale the representation to very
large images, and EigenGS~\cite{tai2025eigengs} initializes it from an eigenspace of image patches. All of these methods
need hundreds to thousands of first-order iterations, that is, from about a second to minutes per image.

\subsection{Fast and Feed-Forward Gaussian Image Fitting}
A second line of work amortizes the fitting with a network trained on many images. Fast 2DGS~\cite{wang2026fast2dgs}
predicts the Gaussian positions and attributes with a deep prior and fine-tunes them, Instant
GaussianImage~\cite{zeng2025instant} predicts an adaptive number of Gaussians before a short optimization,
EllipssianNet~\cite{kim2026ellipssian} learns where to sample them, and AIR~\cite{zeng2026air} trains a feed-forward
predictor self-supervisedly. Gaussifier~\cite{zhou2026gaussifier} predicts a density map, places an adaptive number of
Gaussians by equal-mass Voronoi sampling, and corrects them with six passes of a convolutional refinement network; it
reaches about 40.7~dB on $512\times512$ Kodak crops with about 43k Gaussians in 13.7~ms on an RTX~5090. These methods
are fast, but their quality is bounded by what the network predicts and by a fixed number of refinement passes, they
are trained for hundreds of GPU-hours on up to millions of images, and the feed-forward ones do not keep improving
when more time is available. \ours{} keeps the iterative structure of per-image optimization, needs no network that
predicts the Gaussians, and replaces first-order information by exact local curvature, which raises the quality
reached in a given time and lets it keep improving with more steps.

\subsection{Second-Order Optimization of Gaussian Splats}
Levenberg--Marquardt~\cite{levenberg1944,marquardt1963} is the standard method for nonlinear least squares. In 3D
Gaussian splatting~\cite{kerbl2023gaussians}, 3DGS-LM~\cite{hollein2025lm} replaces Adam in the final phase of
optimization by Levenberg--Marquardt with a matrix-free preconditioned conjugate gradient solver over all Gaussians,
and the method of Pehlivan~\emph{et al.}~\cite{pehlivan2026lmrs} combines Levenberg--Marquardt with residual sampling
and matrix-free Jacobian products. 3DGS$^2$~\cite{lan2025gs2} constructs small Newton systems per Gaussian and parameter
group and solves them in parallel, and 3DGS$^2$-TR~\cite{hsiao2026gs2tr} uses a diagonal curvature approximation in
a trust-region scheme. These methods accelerate 3D reconstructions that take minutes; their solvers run for many
iterations and are not designed for millisecond budgets. \ours{} differs in three respects: it targets the
normalized top-$K$ image rasterizer, for which it assembles the complete $8\times8$ block of each Gaussian, coupling
geometry and color, exactly in one pixel pass; it corrects the block-Jacobi overshoot by pixel ownership; and it
learns the damping and step lengths instead of using a fixed rule, which matters when only a handful of steps are
allowed.

\subsection{Learned Optimization and Learned Nonlinear Least Squares}
Learning to optimize~\cite{andrychowicz2016learning,wichrowska2017learned} replaces hand-designed update rules by
trained networks. In geometric vision, LS-Net~\cite{clark2018lsnet} learns to solve nonlinear least-squares problems
with a recurrent network, BA-Net~\cite{tang2019banet} predicts the damping of a differentiable Levenberg--Marquardt
layer for bundle adjustment, and DeepLM~\cite{huang2021deeplm} runs Levenberg--Marquardt for large problems on deep
learning frameworks. For Gaussian splatting, LeOp-GS~\cite{lei2025leopgs} and Learn2Splat~\cite{pearl2026learn2splat}
learn first-order updates for 3D reconstruction. \ours{} applies the BA-Net idea of a learned damping to a problem with
tens of thousands of small independent blocks and extends it to per-parameter step lengths and corrections, all
predicted per Gaussian from the exact block.

\subsection{Allocation and Relocation of Primitives}
Image-GS adds Gaussians progressively at pixels of large error~\cite{zhang2025imagegs}, and
3DGS-MCMC~\cite{kheradmand2024mcmc} relocates Gaussians of low opacity onto live ones. The relocation of \ours{} serves
a different purpose: it is a single, cheap move inside a millisecond fit, it selects Gaussians by the coverage that the
Gauss--Newton blocks provide, and the learned step is trained with it in the loop.

\section{Problem and Renderer}
\label{sec:background}

\subsection{Normalized Top-$K$ Rasterization}
An image $T\in[0,1]^{3\times H\times W}$ is represented by $N$ Gaussians. Gaussian $i$ has the parameters
\begin{equation}
\vect{u}_i=\big(x_i,\,y_i,\,\log s_{x,i},\,\log s_{y,i},\,\theta_i,\,\vect{c}_i\big)\in\mathbb{R}^{8},
\label{eq:params}
\end{equation}
a center $(x_i,y_i)$ in normalized image coordinates, scales $s_{x,i},s_{y,i}$ normalized by the image width and
height, a rotation $\theta_i$, and a color $\vect{c}_i\in\mathbb{R}^3$. Its pixel-space covariance is
$\Sigma_i=R(-\theta_i)\,\mathrm{diag}(W s_{x,i},H s_{y,i})^2R(-\theta_i)^{\top}$. We use the rasterizer of
Image-GS~\cite{zhang2025imagegs}. For a pixel $\vect{p}$ with the offset $\vect{d}_i=\boldsymbol{\mu}_i-\vect{p}$ to
the projected center $\boldsymbol{\mu}_i$, a Gaussian has the weight
$\alpha_i(\vect{p})=\exp\!\big(-\tfrac12\vect{d}_i^{\top}\Sigma_i^{-1}\vect{d}_i\big)$. The pixel is rendered from
the set $\mathcal{K}(\vect{p})$ of at most $K=10$ Gaussians with the largest weights, normalized to sum to one:
\begin{equation}
I(\vect{p})=\!\!\sum_{i\in\mathcal{K}(\vect{p})}\!\! w_i(\vect{p})\,\vect{c}_i,\qquad
w_i(\vect{p})=\frac{\alpha_i(\vect{p})}{\epsilon+\sum_{k\in\mathcal{K}(\vect{p})}\alpha_k(\vect{p})},
\label{eq:render}
\end{equation}
with $\epsilon=10^{-4}$; we write $S(\vect{p})$ for the denominator. There is no opacity and no depth order. The rasterizer renders an image with $3\cdot10^4$
Gaussians in about two milliseconds on a current graphics card, which is why a fitting method built on it can, in
principle, keep pace with video.

\subsection{Fitting Under a Time Budget}
Given a target $T$, a Gaussian budget $N$, and a time budget $\tau$, we seek parameters
$U=(\vect{u}_1,\dots,\vect{u}_N)$ that minimize
\begin{equation}
L(U)=\tfrac12\sum_{\vect{p}}\big\|\vect{r}(\vect{p})\big\|^2,\qquad \vect{r}(\vect{p})=I(\vect{p})-T(\vect{p}),
\label{eq:loss}
\end{equation}
where the time from receiving $T$ on the graphics card to the final rendering, including initialization, must not
exceed $\tau$. We consider budgets of 8.3, 16.7, 33.3, and 50~ms, which correspond to 120, 60, 30, and 20 frames per
second. The squared error is the objective that PSNR measures, and it makes the problem a nonlinear least-squares
problem, which is the setting in which Gauss--Newton and Levenberg--Marquardt methods~\cite{levenberg1944,
marquardt1963} are most effective. All methods in this paper that we implement start from the same initialization, a
seeded sample of pixel positions with probability proportional to a mixture of the squared image gradient and a
uniform density, with target colors and shapes derived from the local structure tensor (Section~\ref{sec:init}).

\subsection{Why First-Order Steps Are Slow Here}
\label{sec:firstorder}
The parameters of a Gaussian are badly scaled relative to each other: a position change of one pixel can change the
loss as much as a color change of the full range, and the sensitivity of each parameter depends on the size of the
Gaussian and on how many neighbors share its pixels. Adam~\cite{kingma2015adam} compensates with per-parameter
running statistics, which need many iterations to settle; fitting methods built on it therefore take thousands of
iterations~\cite{zhang2024gaussianimage,zhang2025imagegs}. Learned first-order
updates~\cite{andrychowicz2016learning,lei2025leopgs} can shorten this, but they still have to infer the local
curvature from gradients. The structure of~\eqref{eq:render} offers a cheaper source of curvature: every
Gaussian touches only the few hundred pixels inside its support, so its own block of the Gauss--Newton matrix can be
assembled exactly in one pass over the image.

\section{Method}
\label{sec:method}

\begin{figure*}[!t]
\centering
\resizebox{\textwidth}{!}{\input{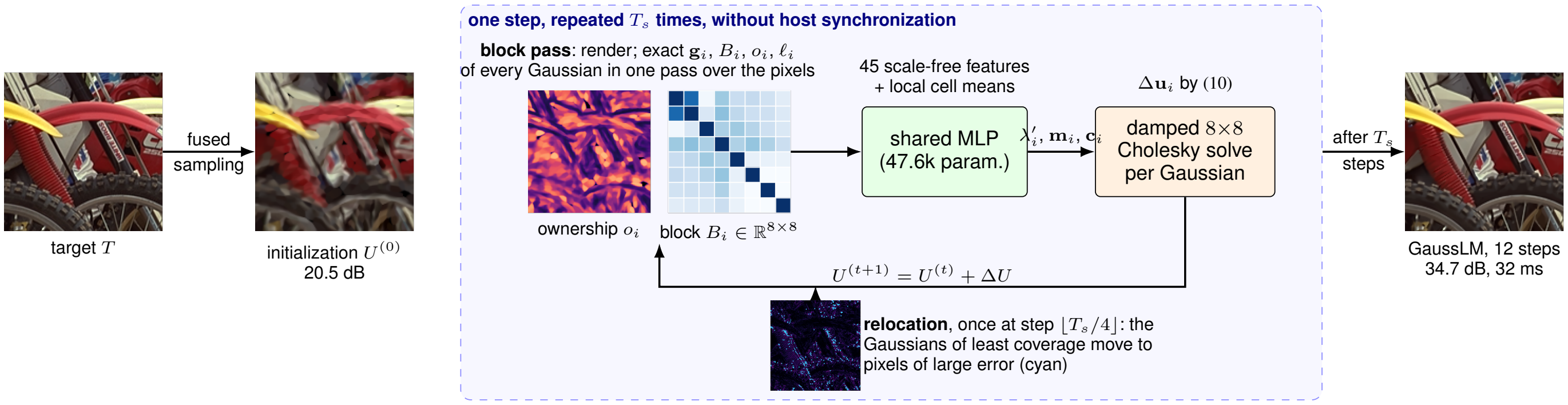}}
\caption{Overview of \ours, illustrated on a region of Kodak \emph{kodim05} with 30k Gaussians. A fused initializer
places $N$ Gaussians from the target in one kernel sequence. Each step renders the current state, assembles for every
Gaussian its exact gradient $\vect{g}_i$ and $8\times8$ Gauss--Newton block $B_i$ in one pass over the pixels (the
block of one Gaussian is shown normalized by its diagonal, in absolute value; position, shape, and color are coupled),
and solves a damped $8\times8$ system per Gaussian. A small
network shared by all Gaussians reads scale-free summaries of $\vect{g}_i$, $B_i$, the undamped Newton step, the local
error, and the residual, and corrects the damping, the step length per parameter, and the step itself. Once per fit,
the Gaussians that cover the least image are moved to pixels with large error. All steps of one fit run without
synchronizing the CPU with the GPU.}
\label{fig:overview}
\end{figure*}

\ours{} fits an image by a short sequence of damped Gauss--Newton steps whose curvature is exact for each Gaussian and
whose damping and step lengths are corrected by a learned network (Fig.~\ref{fig:overview}). This section derives the
per-Gaussian blocks (Section~\ref{sec:blocks}), the block Levenberg--Marquardt step and its normalization by pixel
ownership (Section~\ref{sec:lm}), the learned correction (Section~\ref{sec:learned}), the relocation of weak Gaussians
(Section~\ref{sec:relocation}), and the implementation that makes all of it fit into a few milliseconds
(Section~\ref{sec:implementation}).

\subsection{Initialization}
\label{sec:init}
\emph{Centers.} Gaussian centers are drawn without replacement from the pixel grid: $\lfloor rN\rceil$ with $r=0.3$
uniformly and the rest with probability proportional to $\hat m(\vect{p})^2$, where $\hat m$ is the Euclidean norm of the
Sobel gradients of the three color channels, divided by its maximum over the image. The color of a Gaussian is the
target color at its center, and its rotation is zero unless set by the edge rule below.

\emph{Scales.} The base scale follows the area-proportional law $s_{\mathrm{auto}}=1.25\sqrt{WH/512^2\cdot
30\,000/N}$ pixels. It is multiplied by $(\bar\rho/\rho_{\mathrm{loc}})^{1/4}$, clamped to $[1/2,2]$, where
$\rho_{\mathrm{loc}}$ is the density of drawn centers counted in $8\times8$-pixel cells and box-filtered over
$5\times5$ cells, and $\bar\rho=N/(WH)$; Gaussians in sparse regions thus start larger.

\emph{Edges.} Let $J=G_{\sigma}\ast(\nabla l\,\nabla l^{\top})$ be the structure tensor of the luma $l$, with Sobel
gradients and a Gaussian window of $\sigma=1.5$ pixels, $E=J_{xx}+J_{yy}$ its energy, and
$\chi=\sqrt{(J_{xx}-J_{yy})^2+4J_{xy}^2}/E=(\nu_1-\nu_2)/(\nu_1+\nu_2)$ its coherence. With the energy
$\hat E=\min(1,E/E_{0.99})$ normalized by its 99th percentile over the image, the edge strength is
\begin{equation}
\kappa=\mathrm{clamp}(\chi,0,1)\,\frac{\hat E}{\hat E+0.02}\in[0,1].
\label{eq:kappa}
\end{equation}
A Gaussian is elongated by $\sqrt{1+2\kappa}$ along the edge direction
$\phi=\tfrac12\operatorname{atan2}(2J_{xy},J_{xx}-J_{yy})+\pi/2$ at its center and compressed by the same factor
across it, which keeps its area, and $\theta=-\phi$. In flat or isotropic regions $\kappa\approx0$ and the Gaussian
stays isotropic.

We draw the samples with Gumbel top-$k$ keys~\cite{kool2019stochastic}, which samples without replacement from the
same distribution as sequential multinomial sampling but needs no synchronization with the host, and compute keys,
counts, and parameter rows in three fused kernels. All methods in our experiments start from this initialization.

\subsection{Exact Per-Gaussian Gauss--Newton Blocks}
\label{sec:blocks}
Let $\vect{q}_i=(\mu_{x,i},\mu_{y,i},a_i,b_i,c_i)$ be the projected center and the conic
$\Sigma_i^{-1}=\left(\begin{smallmatrix}a_i&b_i\\ b_i&c_i\end{smallmatrix}\right)$ of Gaussian $i$, so that
$\alpha_i=e^{-\sigma_i}$ with
$\sigma_i=\tfrac12(a_id_x^2+c_id_y^2)+b_id_xd_y$. Within a region where the top-$K$ sets do not change, the rendering
\eqref{eq:render} is a smooth function of the parameters, and its derivatives at pixel $\vect{p}$ are
\begin{equation}
\frac{\partial I}{\partial\vect{c}_i}=w_i\,\mathrm{I}_3,\qquad
\frac{\partial I}{\partial\vect{q}_i}=\vect{e}_i\,\nabla_{\!\vect{q}}\alpha_i^{\top},\qquad
\vect{e}_i=\frac{\vect{c}_i-I}{S},
\label{eq:jac}
\end{equation}
where $\nabla_{\!\vect{q}}\alpha_i=-\alpha_i\,(a_id_x+b_id_y,\;c_id_y+b_id_x,\;\tfrac12d_x^2,\;d_xd_y,\;\tfrac12d_y^2)$.
Because the weights sum to $1-\epsilon/S$, the factor $\vect{e}_i$ is
\begin{equation}
S\,\vect{e}_i=\vect{c}_i-I=\!\!\sum_{k\in\mathcal{K}(\vect{p})\setminus\{i\}}\!\! w_k\,(\vect{c}_i-\vect{c}_k)
+\frac{\epsilon}{S}\,\vect{c}_i,
\label{eq:contrast}
\end{equation}
so that the geometry of a Gaussian is observable only through its color contrast to the other Gaussians of a pixel.
Where a Gaussian covers pixels alone, moving or reshaping it does not change them; its geometric gradient and block
come from the regions it shares with neighbors of a different color, and they are small for a nearly isolated
Gaussian or for neighbors of similar color. The conditioning of the geometric blocks therefore varies strongly between
Gaussians, which a single damping rule cannot reflect (Section~\ref{sec:analysis}).
The center and conic depend on the parameters $(x_i,y_i,\log s_{x,i},\log s_{y,i},\theta_i)$ through a $5\times5$
projection Jacobian $P_i$ that we evaluate in closed form for the exact covariance
$R(-\theta)\,\mathrm{diag}(Ws_x,Hs_y)^2R(-\theta)^{\top}$. Writing $J_i(\vect{p})\in\mathbb{R}^{3\times8}$ for the
Jacobian of $I(\vect{p})$ with respect to $\vect{u}_i$, the gradient and the Gauss--Newton block of Gaussian $i$ are
\begin{equation}
\vect{g}_i=\sum_{\vect{p}}J_i^{\top}\vect{r},\quad
B_i=\sum_{\vect{p}}J_i^{\top}J_i=
\begin{pmatrix}P_i^{\top}G_iP_i & P_i^{\top}C_i^{\top}\\ C_iP_i & \omega_i\,\mathrm{I}_3\end{pmatrix},
\label{eq:block}
\end{equation}
with the geometric block $G_i=\sum_{\vect{p}}\|\vect{e}_i\|^2\nabla_{\!\vect{q}}\alpha_i\nabla_{\!\vect{q}}\alpha_i^{\top}$
the coupling $C_i=\sum_{\vect{p}}w_i\,\vect{e}_i\nabla_{\!\vect{q}}\alpha_i^{\top}$, and
$\omega_i=\sum_{\vect{p}}w_i^2$. Thus every block is determined by
41 sums over the pixels of the Gaussian: 8 gradient entries, the 15 entries of the symmetric $G_i$, the 15 entries of
$C_i$, $\sum w_i^2$, $\sum w_i$, and the local squared error $\sum w_i\|\vect{r}\|^2$ used for damping.

The sums are exact for the rasterizer as implemented, including the normalization by $S$ and the truncation to $K$
Gaussians, and the projection Jacobian is exact also for anisotropic, rotated Gaussians.\footnote{The projection backward pass
released with Image-GS adds the off-diagonal conic term several times, so that its scale and rotation gradients
deviate from finite differences by more than 100\%, sometimes with the wrong sign, while position and color gradients
are exact. Our blocks and gradients use the exact chain rule.}
The blocks neglect only the coupling between different Gaussians that share pixels, $\sum_{\vect{p}}J_i^{\top}J_j$
for $i\neq j$; this is the block-Jacobi approximation of the full Gauss--Newton matrix, which has $N$ blocks of size
$8\times8$ on its diagonal but $\mathcal{O}(NK)$ nonzero off-diagonal blocks. Section~\ref{sec:lm} corrects for the
neglected coupling.

The sums are computed in two passes. The first pass assigns one thread to each pixel. It reads the top-$K$ list that
the forward pass of the rasterizer has already written, recomputes the $K$ weights, the rendering, and the residual,
stores the normalization and residual of the pixel, and counts the pixels of every Gaussian. A prefix sum of the
counts and a second scatter build, for every Gaussian, the list of its pixels. The second pass assigns a group of
eight lanes to each Gaussian, which accumulate the 41 sums over that list and reduce them by warp shuffles, so that no
atomic operation is needed. The cost is linear in the number of pixel--Gaussian pairs, $\mathcal{O}(HWK)$, and
independent of how the pairs are distributed over the Gaussians.

\subsection{Block Levenberg--Marquardt with Ownership Scaling}
\label{sec:lm}
For each Gaussian we solve the damped system
\begin{equation}
\big(B_i+\lambda_i\,\mathrm{diag}(B_i)+\mu\,\bar D\big)\,\boldsymbol{\delta}_i=-\vect{g}_i,
\label{eq:lmsolve}
\end{equation}
where $\bar D$ is the diagonal matrix of the mean of $\mathrm{diag}(B_j)$ over all Gaussians, $\mu=10^{-3}$ keeps
blocks of Gaussians with almost no pixels invertible, and $\lambda_i$ is a per-Gaussian damping in the sense of
Marquardt~\cite{marquardt1963}. The $8\times8$ systems are solved by a Cholesky factorization in registers, one thread
per Gaussian.

Applying all $N$ solutions at once overshoots wherever Gaussians overlap, because each of them tries to remove the
full residual of the shared pixels. We scale each step by the \emph{ownership}
\begin{equation}
o_i=\frac{\sum_{\vect{p}}w_i(\vect{p})^2}{\sum_{\vect{p}}w_i(\vect{p})}\in(0,1],\qquad
\Delta\vect{u}_i=o_i\,\boldsymbol{\delta}_i,
\label{eq:ownership}
\end{equation}
the weighted mean of the Gaussian's own normalized weight over its pixels. A Gaussian that owns its pixels alone has
$o_i=1$; one of $m$ Gaussians that share their pixels equally has $o_i=1/m$. The scaling is exact in the following
model case.

\begin{proposition}
\label{prop:ownership}
Let $m$ Gaussians share a set $\Omega$ of pixels with equal weights $w_i(\vect{p})=1/m$ for $\vect{p}\in\Omega$ and have
no other pixels, and consider the color parameters only, with $\lambda=\mu=0$. Then the summed block-Jacobi update
changes the rendering on $\Omega$ by $-m\,\bar{\vect{r}}$, where $\bar{\vect{r}}$ is the mean residual on $\Omega$,
whereas the update scaled by~\eqref{eq:ownership} changes it by $-\bar{\vect{r}}$, which is the exact least-squares
correction of the color subproblem.
\end{proposition}

\begin{IEEEproof}
For the colors, $B_i=\sum_{\Omega}w_i^2\,\mathrm{I}_3=(|\Omega|/m^2)\,\mathrm{I}_3$ and
$\vect{g}_i=\sum_{\Omega}w_i\vect{r}=(|\Omega|/m)\,\bar{\vect{r}}$, so $\boldsymbol{\delta}_i=-m\,\bar{\vect{r}}$ for every
$i$. The rendering is linear in the colors, and all $m$ updates change it by
$\sum_iw_i\boldsymbol{\delta}_i=m\cdot\frac1m\cdot(-m\bar{\vect{r}})=-m\bar{\vect{r}}$. With $o_i=(|\Omega|/m^2)/(|\Omega|/m)=1/m$
the change is $-\bar{\vect{r}}$. A constant change of the rendering on $\Omega$ is all that the color subproblem can
achieve, and $-\bar{\vect{r}}$ minimizes $\sum_{\Omega}\|\vect{r}+\vect{v}\|^2$ over constant $\vect{v}$.
\end{IEEEproof}

In general the weights are not equal and the geometric parameters interact, so~\eqref{eq:ownership} is a heuristic
correction of the block-Jacobi overshoot; it is cheap, since $\sum w_i^2$ and $\sum w_i$ are already part of the
block, and it makes the undamped iteration stable in our experiments. Each component of the step is finally limited by
a trust radius (0.02 of the image size for positions and 0.5 for log-scales, rotation, and colors), positions and
log-scales are clamped to valid ranges, and the scale update is multiplicative because the parameters are
$\log s$.

The damping is adapted per Gaussian. We keep the local squared error $\ell_i=\sum_{\vect{p}}w_i\|\vect{r}\|^2$ of
the previous step and set $\lambda_i\leftarrow3\lambda_i$ if $\ell_i$ increased and $\lambda_i\leftarrow0.7\lambda_i$
otherwise, within $[0.02,30]$ and starting from $\lambda_i=0.3$. Unlike classical Levenberg--Marquardt, a step is never
rejected: rejection would require an extra rendering and a host decision per step, and with thousands of nearly
independent Gaussians the per-Gaussian damping does the same job. We call this method \emph{analytic LM}; it has no
trained parameters.

\subsection{Learned Correction of the LM Step}
\label{sec:learned}
Analytic LM uses one damping rule and one step length for every Gaussian and every parameter, although the quality of
the block-Jacobi model varies: it is poor for small Gaussians covered by large neighbors, for Gaussians at the
boundary of a top-$K$ set, and in the first steps after initialization. We let a network decide these quantities per
Gaussian. Its inputs are 45 scale-free features of each Gaussian: the gradient normalized by the square root of the
block diagonal (8), the logarithm of the block diagonal relative to its mean over Gaussians (8), the undamped Newton
step $-(B_i+\mu\bar D)^{-1}\vect{g}_i$ divided by the trust radius (8), the ownership $o_i$, the logarithm of the
local error relative to its mean, the logarithm of $\lambda_i$, an encoding of the state (normalized position,
centered log-scales, $\sin2\theta$, $\cos2\theta$, color; 9), the residual at the Gaussian's center and its box-filtered
signed and absolute values (7), and the step index and inverse horizon (2). Gradient-like features are compressed by
$\mathrm{sign}(x)\log(1+|x|)$ after division by their mean magnitude over all Gaussians. The features are concatenated
with their means over the Gaussians in the same cell of a $32\times32$ grid, which provides local context at constant
cost, and a multilayer perceptron with three hidden layers of width 128, layer normalization, and SiLU activations
(47.6k parameters) maps the 90 inputs to 17 outputs $\vect{z}_i$ per Gaussian. They define
\begin{align}
\lambda_i'&=\lambda_i\,e^{3\tanh z_{i,0}},\qquad
A_i'=B_i+\lambda_i'\,\mathrm{diag}(B_i)+\mu\bar D,\nonumber\\
\boldsymbol{\delta}_i'&=o_i\,\vect{m}_i\odot A_i'^{-1}(-\vect{g}_i)+0.25\,\vect{t}\odot\tanh\vect{z}_{i,9:16},\nonumber\\
\Delta\vect{u}_i&=\vect{t}\odot\tanh\!\big(\boldsymbol{\delta}_i'\oslash\vect{t}\big),\qquad
\vect{m}_i=e^{1.5\tanh\vect{z}_{i,1:8}},
\label{eq:learned}
\end{align}
that is, a corrected damping, a per-parameter step multiplier $\vect{m}_i$, and a small additive correction, where
$\vect{t}$ is the vector of trust radii and the final $\tanh$ replaces the hard clamp by a soft one. The output layer is initialized to zero, so
the untrained network reproduces analytic LM with a soft trust region, and training starts from a working optimizer.
The network never sees pixels directly: everything it knows about the image enters through the exact block of each
Gaussian, the residual around it, and the local context, which is why a small network suffices.

\emph{Training.} We unroll $T$ steps on a batch of eight random $512\times512$ crops of the 1358 training images of
CLIC~\cite{clicdataset} and DIV2K~\cite{agustsson2017div2k}, with $N$ drawn uniformly within $\pm15\%$ of $30\,000$,
and minimize the step-weighted logarithmic error
\begin{equation}
\mathcal{L}=\sum_{t=1}^{T}\gamma^{T-t}\log_{10}\mathrm{MSE}\big(I^{(t)},T\big),\qquad\gamma=0.9,
\label{eq:trainloss}
\end{equation}
where $I^{(t)}$ is the rendering after step $t$. The logarithm weights an improvement from 40 to 41~dB as much as one
from 30 to 31~dB, which keeps late steps from being ignored. The gradients $\vect{g}_i$ and blocks $B_i$ are inputs
and are not differentiated, but the renderings after each step are, so the loss reaches the network through the
damped solve~\eqref{eq:learned}, which is differentiable with respect to $\lambda_i'$, and through all subsequent
states. A horizon drawn per batch lets one network serve all step counts up to 24. A fit of more than $H=24$
steps makes $H$ learned steps, with the step features and the relocation of an $H$-step fit, and continues with
analytic LM steps from the learned state and damping (Section~\ref{sec:long}). We train
with AdamW~\cite{loshchilov2019adamw} in three stages: 4 steps for 25 epochs (learning rate $3\cdot10^{-4}$), a
random horizon from $\{6,8,10,12\}$ for 20 epochs, and 15 epochs with relocation in the loop
(Section~\ref{sec:relocation}) and a horizon from $\{4,6,8,10,12\}$ (both $2\cdot10^{-4}$). Each stage starts from the
previous one and selects the checkpoint with the best PSNR on the 100 validation images of DIV2K. The three stages
take 45, 69, and 47 minutes, 2.7~hours in total on one RTX~4090.

\subsection{Relocation of Weak Gaussians}
\label{sec:relocation}
Gauss--Newton steps refine each Gaussian where it is; none of them can move a Gaussian across the image to a region
that needs it. After initialization, some Gaussians end up in flat regions where neighbors already explain the
pixels, while thin structures and textures remain underrepresented. The blocks reveal the former directly: the
\emph{coverage} $\sum_{\vect{p}}w_i(\vect{p})$ of a Gaussian, available from the block without extra work, is the
number of pixels it effectively explains. Once per fit, at step $\max(1,\lfloor T/4\rfloor)$, we take the
$\lfloor fN\rfloor$ Gaussians with the smallest coverage, $f=\min(0.2,\,0.025\,T)$, and move them to pixels drawn
without replacement with probability proportional to $\|\vect{r}(\vect{p})\|_1^5$, again by Gumbel top-$k$ keys. A
moved Gaussian is placed at the pixel center with the target color, zero rotation, the isotropic scale
$0.6\,s_{\mathrm{auto}}$, and the initial damping. The blocks of that step are then recomputed so that the moved
Gaussians take part in it.

The exponent 5 concentrates the new Gaussians on the largest errors while still spreading them over several
structures. Relocation costs one additional block pass, about the cost of one step, so it pays off only when enough
steps remain to fit the new Gaussians: we enable it for fits of at least five steps, a threshold chosen on DIV2K
validation images. The last training stage includes relocation in the unrolled fits, which teaches the network to
treat freshly placed Gaussians, whose blocks differ from those of the rest; the trained network is also better without
relocation (Section~\ref{sec:ablation}). The coverage criterion is related to the dead-Gaussian relocation of
3DGS-MCMC~\cite{kheradmand2024mcmc}, which moves Gaussians of low opacity onto existing ones; here there is no
opacity, and the target of a move is the residual rather than another Gaussian.

\subsection{Real-Time Implementation}
\label{sec:implementation}
A fit with 30k Gaussians consists of hundreds of small kernels, so launch and synchronization overhead dominates
unless they are removed. We remove every synchronization of the host with the device from the fit except the one
inherent in the rasterizer, which needs the number of tile intersections to allocate its sort buffers: constants are
cached on the device, data-dependent branches are replaced by selections, sampling uses Gumbel keys instead of
multinomial sampling, and the step index enters the network as a device tensor. The feature computation, the network
in half precision, and the update of one step are captured once per problem size as a CUDA graph and replayed for every
step and every horizon. The final rendering calls the rasterizer kernels directly, without the autograd wrapper, and is
bitwise identical to the standard rendering. Algorithm~\ref{alg:fit} summarizes a fit.

The number of steps $T_s$, on which the relocation step, the relocated fraction, and the step features depend, is
fixed before the fit. For a time budget $\tau$, we take the largest $T_s$ whose mean time, measured once per GPU, image
size, and Gaussian budget, is within $\tau$. Since a step costs a fixed sequence of kernels whose work grows with the
number of pixel--Gaussian pairs, its time varies little between images (Section~\ref{sec:latency}), and the table
needs no adaptation to the content.

\begin{algorithm}[!t]
\caption{\ours{} fit of one image}
\label{alg:fit}
\begin{algorithmic}[1]
\REQUIRE target $T$, budget $N$, number of steps $T_s$
\STATE $U\leftarrow$ \textsc{Init}$(T,N)$; $\lambda_i\leftarrow0.3$; $\ell^{\mathrm{prev}}\leftarrow\infty$;
$H\leftarrow\min(T_s,24)$
\FOR{$t=0$ \TO $T_s-1$}
\STATE render $U$; compute $\{\vect{g}_i,B_i,o_i,\ell_i\}$ \hfill (Sec.~\ref{sec:blocks})
\IF{$H\ge5$ \AND $t=\max(1,\lfloor H/4\rfloor)$}
\STATE move the $\lfloor fN\rfloor$ Gaussians of least coverage to high-error pixels; recompute the blocks
\ENDIF
\STATE $\lambda_i\leftarrow\lambda_i\cdot(3$ if $\ell_i>\ell_i^{\mathrm{prev}}$ else $0.7)$; $\ell^{\mathrm{prev}}\leftarrow\ell$
\IF{$t<H$}
\STATE $\vect{z}\leftarrow$ \textsc{MLP}(features, cell means; $t/H$, $1/H$) \hfill (Sec.~\ref{sec:learned})
\STATE $U\leftarrow U+\Delta U$ by~\eqref{eq:learned}
\ELSE
\STATE $U\leftarrow U+\Delta U$ by~\eqref{eq:lmsolve} and~\eqref{eq:ownership} \hfill (analytic LM)
\ENDIF
\ENDFOR
\RETURN rendering of $U$
\end{algorithmic}
\end{algorithm}

\section{Experiments}
\label{sec:experiments}

\subsection{Setup}
\label{sec:setup}
\emph{Data.} We evaluate on the 24 Kodak images~\cite{kodakdataset} at their native $768\times512$ resolution, on the
44 images of the Image-GS collection~\cite{imagegsdataset} (``Intel''), and on the 250 images of the CLIC professional
test set~\cite{clicdataset}, the latter two center-cropped to a square and resized to $512\times512$. None of these
images was used for training, validation, checkpoint selection, or the choice of any hyperparameter; all such choices
were made on the DIV2K validation images~\cite{agustsson2017div2k}. The comparison with other methods
(Section~\ref{sec:baselines}) uses the $512\times512$ crops of all three sets prepared by one benchmark harness, the
size of the published Kodak results of Gaussifier~\cite{zhou2026gaussifier}, so that every method runs on the same
inputs with its released settings; native and higher resolutions follow in Section~\ref{sec:scaling}.

\emph{Budget and timing.} Unless stated otherwise, every method fits $N=30\,000$ Gaussians. All times are measured on
one NVIDIA RTX~4090 with PyTorch~2.4 and CUDA~11.8 under Windows. For \ours{} and the learned optimizers, the timed
region starts with the target already on the GPU and ends with the final rendering; it includes the initialization,
every step, the relocation, and the final rendering, and it is closed by a CUDA synchronization. We report the median
of three timed repetitions after two warm-up fits and after a three-second warm-up of the GPU at the start of each
run, averaged over the images. An equal-time comparison selects, for each method and image set, the largest number
of steps whose mean time is within the budget.

\emph{Metrics.} PSNR and SSIM~\cite{wang2004ssim} are computed on the RGB image in $[0,1]$, LPIPS~\cite{zhang2018lpips}
with the AlexNet backbone. Paired differences are reported with 95\% bootstrap confidence intervals over images.

\emph{Methods.} We compare \ours{} with Adam~\cite{kingma2015adam} and with analytic LM (Section~\ref{sec:lm}) on
the same rasterizer and from the same initialization, and in Section~\ref{sec:baselines} with the released
implementations of GaussianImage~\cite{zhang2024gaussianimage}, GaussianImage++~\cite{li2026gaussianimagepp},
Image-GS~\cite{zhang2025imagegs}, and Fast 2DGS~\cite{wang2026fast2dgs}. Adam minimizes the same squared error with
per-group learning rates on $(x,y)$, $\log s$, $\theta$, and the colors. Its gradient is computed by the pixel pass of
our blocks, so that it shares every kernel with \ours{} except the solve and the network, and it runs without host
synchronization; its iterates equal those of Adam with the autograd renderer and the exact projection gradient to
within floating-point summation order. The learning rates were scaled by a factor of two, the best of
$\{1,2,4,8,16\}$ on the DIV2K validation crops at 2 to 24 iterations.

\subsection{Fitting Within a Frame}
\label{sec:main}
\begin{table*}[!t]
\caption{PSNR (dB) at equal time with 30k Gaussians on an RTX~4090; the number of steps (Adam: iterations) that fits
into the budget is given in parentheses. The time includes initialization and final rendering. Kodak at native
$768\times512$, Intel and CLIC at $512\times512$. All methods share the rasterizer, the initialization, and the
gradient kernel. Brackets give the paired 95\% confidence interval of the difference to \ours.}
\label{tab:main}
\centering
\footnotesize
\setlength{\tabcolsep}{3.6pt}
\begin{tabular}{llcccc}
\toprule
Budget & Data & Adam & analytic LM & learned LM w/o relocation & \ours\\
\midrule
\multirow{3}{*}{8.3~ms (120~fps)} & Kodak & 27.45 (2) {\scriptsize[$-4.81,-3.99$]} & 29.59 (2) & 31.40 (2) {\scriptsize[$-0.51,-0.37$]} & \textbf{31.84} (2)\\
 & Intel & 27.51 (2) {\scriptsize[$-8.09,-6.82$]} & 31.10 (2) & 33.88 (2) {\scriptsize[$-1.17,-0.96$]} & \textbf{34.95} (2)\\
 & CLIC & 29.41 (2) {\scriptsize[$-7.37,-6.65$]} & 33.28 (2) & 35.59 (2) {\scriptsize[$-0.86,-0.77$]} & \textbf{36.41} (2)\\
\midrule
\multirow{3}{*}{16.7~ms (60~fps)} & Kodak & 30.00 (7) {\scriptsize[$-5.93,-5.25$]} & 34.64 (8) & \textbf{35.62} (6) {\scriptsize[$-0.01,+0.08$]} & 35.58 (5)\\
 & Intel & 32.04 (8) {\scriptsize[$-9.21,-8.11$]} & 38.42 (8) & 40.55 (6) {\scriptsize[$-0.25,-0.02$]} & \textbf{40.68} (5)\\
 & CLIC & 33.32 (7) {\scriptsize[$-8.08,-7.54$]} & 39.29 (8) & 40.94 (6) {\scriptsize[$-0.23,-0.14$]} & \textbf{41.13} (5)\\
\midrule
\multirow{3}{*}{33.3~ms (30~fps)} & Kodak & 32.69 (16) {\scriptsize[$-5.51,-5.00$]} & 36.19 (16) & 37.19 (13) {\scriptsize[$-0.91,-0.62$]} & \textbf{37.95} (12)\\
 & Intel & 35.22 (16) {\scriptsize[$-9.97,-8.80$]} & 41.52 (18) & 43.49 (14) {\scriptsize[$-1.30,-0.89$]} & \textbf{44.58} (14)\\
 & CLIC & 36.60 (16) {\scriptsize[$-7.93,-7.45$]} & 41.63 (18) & 43.08 (14) {\scriptsize[$-1.29,-1.12$]} & \textbf{44.29} (14)\\
\midrule
\multirow{3}{*}{50~ms (20~fps)} & Kodak & 34.16 (24) {\scriptsize[$-4.57,-4.10$]} & 36.55 (20) & 37.50 (16) {\scriptsize[$-1.17,-0.82$]} & \textbf{38.49} (16)\\
 & Intel & 37.54 (24) {\scriptsize[$-7.82,-6.83$]} & 41.75 (20) & 43.78 (16) {\scriptsize[$-1.28,-0.84$]} & \textbf{44.84} (16)\\
 & CLIC & 38.53 (24) {\scriptsize[$-6.20,-5.81$]} & 41.86 (20) & 43.32 (16) {\scriptsize[$-1.30,-1.13$]} & \textbf{44.54} (16)\\
\bottomrule
\end{tabular}
\end{table*}

Table~\ref{tab:main} compares four optimizers that share the rasterizer, the initialization, and the kernel that
computes the gradient. The entries of the LM variants come from one run and those of Adam from a second run with the
same warm-up (Section~\ref{sec:setup}). An Adam iteration takes about 1.7~ms, less than a step of \ours, so that Adam
completes 16 iterations at 30~fps against 12 to 14 steps. Analytic LM, without any training, is nevertheless 3.5 to
6.3~dB better than Adam at 30 frames per second, which shows that the exact curvature, not the training, is the main
source of the gain. The learned correction adds 1.0 to 2.8~dB over analytic LM at every budget, and relocation another
0.8 to 1.2~dB at 30 and 20 frames per second. In total, \ours{} is 4.3 to 9.4~dB ahead of Adam at the same time.
At 60 frames per second, \ours{} fits five steps into the budget, one of which is spent on relocation; there it ties
with the learned LM without relocation on Kodak and leads by 0.1 to 0.2~dB on Intel and CLIC. Two steps of \ours{}
at 120 frames per second are 1.8 to 3.1~dB ahead of Adam with twice the time, and five steps at 60 frames per second
are 1.4 to 3.1~dB ahead of Adam with three times the time. The relocation policy was chosen on DIV2K before these tests and is not tuned
per budget.

\begin{figure*}[!t]
\centering
\includegraphics[width=\textwidth]{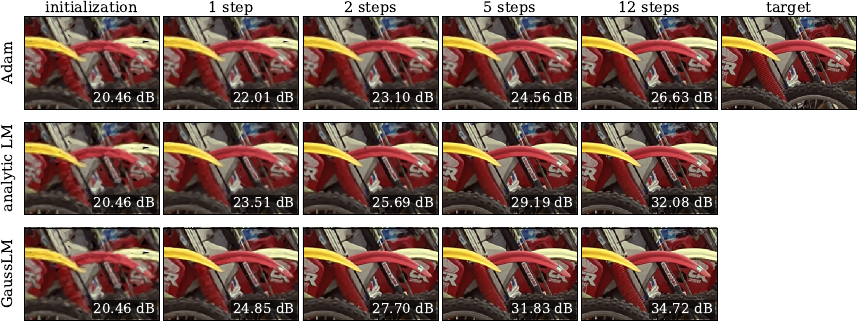}
\caption{Fits from the same initialization of 30k Gaussians (Kodak \emph{kodim05}, $768\times512$) after a given
number of steps; each column is a separate fit of that length, and the PSNR is that of the whole image. Adam uses the
same rasterizer and squared error. Fits of five and more steps of \ours{} include the relocation.}
\label{fig:evolution}
\end{figure*}

Fig.~\ref{fig:evolution} shows where the gain comes from. Twelve Adam iterations gain 6.2~dB, and the spokes of the
wheel are still a blur. A single Gauss--Newton step gains 3.1~dB, and the learned
step 4.4~dB; after two steps \ours{} is ahead of twelve Adam iterations, and after twelve steps it resolves the
individual spokes, 2.6~dB above analytic LM, at the 30~fps budget.

\subsection{Comparison With Other Fitting Methods}
\label{sec:baselines}
\begin{table}[!t]
\caption{Comparison with other fitting methods on $512\times512$ crops, 30k Gaussians, RTX~4090, PSNR (dB). Each
baseline runs its released optimization until the first update that ends after the budget; its timer starts after
its initialization and excludes the final rendering. The time of \ours{} includes both; its number of steps and
measured time are given.}
\label{tab:baselines}
\centering
\footnotesize
\setlength{\tabcolsep}{3.5pt}
\begin{tabular}{llccc}
\toprule
Budget & Method & Kodak & Intel & CLIC\\
\midrule
\multirow{6}{*}{33~ms} & GaussianImage~\cite{zhang2024gaussianimage} & 10.33 & 8.62 & 8.50\\
 & GaussianImage++~\cite{li2026gaussianimagepp} & 7.74 & 6.66 & 6.90\\
 & Image-GS~\cite{zhang2025imagegs} & 23.90 & 21.57 & 24.56\\
 & Fast 2DGS~\cite{wang2026fast2dgs} & 27.83 & 26.66 & 28.98\\
 & \ours, 13 steps (32~ms) & \textbf{40.19} & \textbf{43.27} & \textbf{43.09}\\
\midrule
\multirow{5}{*}{0.1~s} & GaussianImage & 11.66 & 9.91 & 9.94\\
 & GaussianImage++ & 13.19 & 11.94 & 12.58\\
 & Image-GS & 26.38 & 24.58 & 27.56\\
 & Fast 2DGS & 29.42 & 28.87 & 31.15\\
 & \ours, 32 steps (67--68~ms) & \textbf{41.71} & \textbf{44.85} & \textbf{44.57}\\
\midrule
\multirow{4}{*}{0.3~s} & GaussianImage & 14.97 & 13.12 & 13.37\\
 & GaussianImage++ & 25.01 & 24.67 & 25.22\\
 & Image-GS & 28.34 & 26.99 & 30.01\\
 & Fast 2DGS & 31.39 & 31.27 & 33.22\\
\midrule
\multirow{4}{*}{1~s} & GaussianImage & 23.79 & 22.36 & 22.36\\
 & GaussianImage++ & 31.16 & 29.88 & 30.60\\
 & Image-GS & 30.81 & 30.14 & 32.61\\
 & Fast 2DGS & 33.79 & 34.26 & 35.75\\
\midrule
\multicolumn{2}{l}{\ours, 2 steps (8--10~ms)} & 33.28 & 34.16 & 35.63\\
\multicolumn{2}{l}{\ours, 5 steps (16--17~ms)} & 37.47 & 39.68 & 40.19\\
\multicolumn{2}{l}{\ours, 64 steps (121--122~ms)} & 42.19 & 45.88 & 45.16\\
\bottomrule
\end{tabular}
\end{table}

Table~\ref{tab:baselines} compares \ours{} with the released implementations of four fitting methods, run by one
benchmark harness on the same $512\times512$ crops and evaluated on the saved 8-bit renderings. Following the
protocol of the harness, the timer of an iterative baseline starts after its initialization, including the network
prediction of Fast 2DGS, synchronizes after every update, and stops after the first update that ends beyond the
budget, so that its mean time at the 33~ms budget is 36 to 68~ms. The time of \ours{} includes the initialization, the
final rendering, and the per-image overhead of the harness, which makes it up to 3~ms longer than in
Table~\ref{tab:main}. The protocol therefore favors the baselines. Methods that start from a random or uniform
initialization, GaussianImage and GaussianImage++, complete only a few iterations in 33~ms and remain far from a usable
fit even after 0.3~s. Image-GS and Fast 2DGS start from content-adaptive initializations and are usable after tens of
milliseconds, but they gain slowly: after one second Fast 2DGS, the strongest baseline, reaches 33.8 to 35.8~dB. Within
the 33~ms budget \ours{} is 12.4 to 16.6~dB above Fast 2DGS at the same budget; two steps of \ours{}, 8 to 10~ms, come
within 0.1 to 0.5~dB of its result after one second, and five steps exceed that result by 3.7 to 5.4~dB.
\begin{table}[!t]
\caption{SSIM ($\uparrow$) and LPIPS-AlexNet ($\downarrow$) of the runs in Table~\ref{tab:baselines}
($512\times512$, 30k Gaussians, RTX~4090).}
\label{tab:perceptual}
\centering
\footnotesize
\setlength{\tabcolsep}{2.6pt}
\begin{tabular}{lcccccc}
\toprule
 & \multicolumn{2}{c}{Kodak} & \multicolumn{2}{c}{Intel} & \multicolumn{2}{c}{CLIC}\\
\cmidrule(lr){2-3}\cmidrule(lr){4-5}\cmidrule(lr){6-7}
Method & SSIM & LPIPS & SSIM & LPIPS & SSIM & LPIPS\\
\midrule
Image-GS, 33~ms & 0.607 & 0.479 & 0.624 & 0.419 & 0.695 & 0.395\\
Fast 2DGS, 33~ms & 0.790 & 0.266 & 0.839 & 0.172 & 0.853 & 0.206\\
\ours, 2 steps & 0.895 & 0.123 & 0.944 & 0.034 & 0.932 & 0.081\\
\ours, 5 steps & 0.942 & 0.068 & 0.975 & 0.011 & 0.965 & 0.037\\
\ours, 13 steps & \textbf{0.966} & \textbf{0.036} & \textbf{0.987} & \textbf{0.004} & \textbf{0.980} & \textbf{0.018}\\
\midrule
GaussianImage++, 1~s & 0.842 & 0.170 & 0.844 & 0.170 & 0.824 & 0.242\\
Image-GS, 1~s & 0.869 & 0.169 & 0.913 & 0.084 & 0.915 & 0.118\\
Fast 2DGS, 1~s & 0.923 & 0.102 & 0.954 & 0.033 & 0.950 & 0.066\\
\bottomrule
\end{tabular}
\end{table}

The structural and perceptual metrics give the same ranking (Table~\ref{tab:perceptual}). Within 33~ms, the LPIPS of
\ours{} is 0.004 to 0.036 against 0.17 to 0.27 for Fast 2DGS, and with five steps \ours{} is better in both SSIM and
LPIPS than every baseline after one second on all three sets.

Fig.~\ref{fig:tradeoff} shows the same numbers as curves: the curve of \ours{} lies above those of all iterative
baselines over the whole range from 8~ms to one second, and it reaches within the frame time a quality that none of
them reaches in a second.

\begin{figure*}[!t]
\centering
\includegraphics[width=\textwidth]{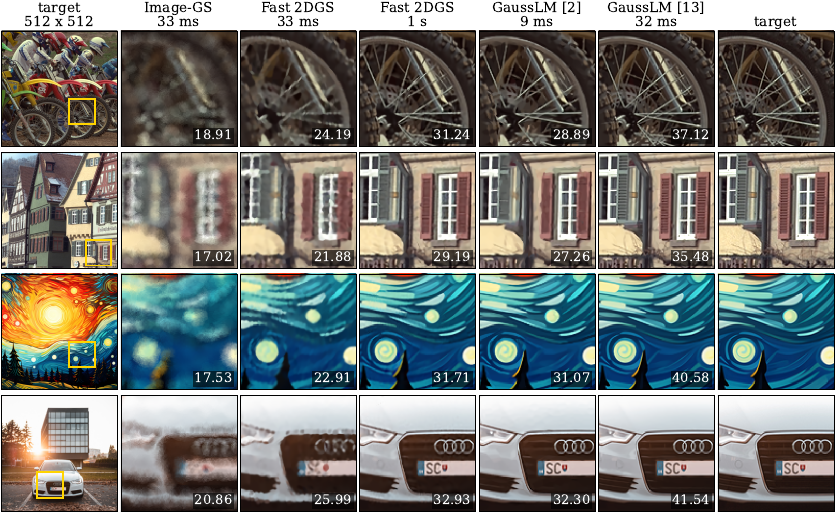}
\caption{Renderings of the benchmark harness ($512\times512$, 30k Gaussians, RTX~4090), from top to bottom Kodak
\emph{kodim05} and \emph{kodim08}, an image of the Image-GS collection, and an image of CLIC. The yellow box marks the
enlarged region, and the number in each panel is the PSNR (dB) of the whole image. \ours{}~[$k$] denotes $k$ steps.}
\label{fig:qualitative}
\end{figure*}

Fig.~\ref{fig:qualitative} compares the renderings. Within 33~ms, Image-GS is still a blurred version of its
initialization, and Fast 2DGS renders the coarse structure with smeared edges. After one second, Fast 2DGS recovers most edges, but thin spokes, window bars, and the lettering of the
license plate remain soft. \ours{} comes within 0.6 to 2.4~dB of this result in 9~ms with two steps and, within the
30~fps budget, renders these structures sharply, 5.9 to 8.9~dB above Fast 2DGS after one second on these images.

The feed-forward predictor Gaussifier~\cite{zhou2026gaussifier} requires a newer CUDA toolchain than our measurement
environment, and we therefore quote its published Kodak numbers on $512\times512$ crops: 35.97~dB with 20k and 41.56~dB with 50k Gaussians,
and 40.73~dB with an adaptive budget of about 43k Gaussians in 13.7~ms on an RTX~5090. On the same set at
$512\times512$ (Section~\ref{sec:scaling}), \ours{} reaches 35.85 and 40.32~dB with 20k and 50k Gaussians at 60 frames
per second and 37.65 and 43.36~dB at 30 frames per second, on a GPU of the previous generation. At the shortest budgets
the two approaches are therefore comparable, while \ours{} continues to improve with time; it was trained in
2.7~GPU-hours on 1358 images.

\subsection{Ablation}
\label{sec:ablation}
\begin{table}[!t]
\caption{Ablation on Kodak ($768\times512$, 30k Gaussians, RTX~4090): PSNR (dB) at equal time, steps in parentheses.
``Zero'' sets the named outputs of the trained network to zero, which keeps its cost but removes its effect.}
\label{tab:ablation}
\centering
\footnotesize
\setlength{\tabcolsep}{4pt}
\begin{tabular}{lcc}
\toprule
Variant & 8.3~ms & 33.3~ms\\
\midrule
\ours{} (stage 3, relocation) & \textbf{31.84} (2) & \textbf{37.95} (12)\\
\midrule
\multicolumn{3}{l}{\emph{Analytic step}}\\
analytic LM & 29.59 (2) & 36.20 (16)\\
\quad without ownership scaling & 21.32 (2) & 22.96 (10)\\
\quad diagonal instead of full blocks & 27.37 (2) & 34.24 (16)\\
\quad fixed instead of adaptive damping & 29.55 (2) & 34.84 (12)\\
\midrule
\multicolumn{3}{l}{\emph{Learned outputs of \ours}}\\
zero damping output & 31.67 (2) & 37.27 (12)\\
zero step multipliers & 30.42 (2) & 36.65 (12)\\
zero additive correction & 30.88 (2) & 37.33 (12)\\
zero all outputs & 29.72 (2) & 36.53 (12)\\
\midrule
\multicolumn{3}{l}{\emph{Training stages and relocation}}\\
stage 1 ($T=4$) & 31.55 (2) & 36.68 (13)\\
stage 2 ($T\in\{6,\dots,12\}$) & 31.40 (2) & 37.19 (13)\\
stage 2 + relocation at test time & 31.40 (2) & 37.85 (12)\\
\ours{} without relocation & 31.84 (2) & 37.10 (13)\\
analytic LM + relocation & 29.59 (2) & 37.20 (16)\\
\bottomrule
\end{tabular}
\end{table}

Table~\ref{tab:ablation} separates the components. The ownership scaling is essential: without it the block-Jacobi
step overshoots wherever Gaussians overlap, and the fit stalls at 23~dB. The full $8\times8$ blocks are worth
2.2 and 2.0~dB over their diagonal at the two budgets, which shows that the coupling between position, shape, and
color of one Gaussian matters even though the coupling between Gaussians is ignored. The per-Gaussian adaptation of
the damping is worth 1.4~dB at 30 frames per second and nothing at two steps, where it has not yet acted.

Each output of the network contributes. Zeroing the step multipliers costs the most at both budgets, 1.4 and 1.3~dB;
the additive correction matters most for the first steps, and the damping output for the later ones. With all outputs
zeroed, the trained model computes the analytic step but still pays for the network, and it is 2.1 and 1.4~dB behind;
the learned correction therefore more than recovers its cost. The second training stage, with longer horizons, gains
0.5~dB at 30 frames per second over the first and loses 0.15~dB at two steps. Relocation added at test time to the
stage-2 model already gives most of its benefit, 0.66~dB, and the third stage, trained with relocation in the loop,
adds 0.1~dB at 30 frames per second and 0.44~dB at two steps, where relocation is not applied, so that this gain comes
from the training itself; relocation also helps analytic LM by 1.0~dB. Relocation is applied only from five steps on and is therefore
inactive at 8.3~ms.

\subsection{What the Learned Step Does}
\label{sec:analysis}
\begin{figure*}[!t]
\centering
\includegraphics[width=\textwidth]{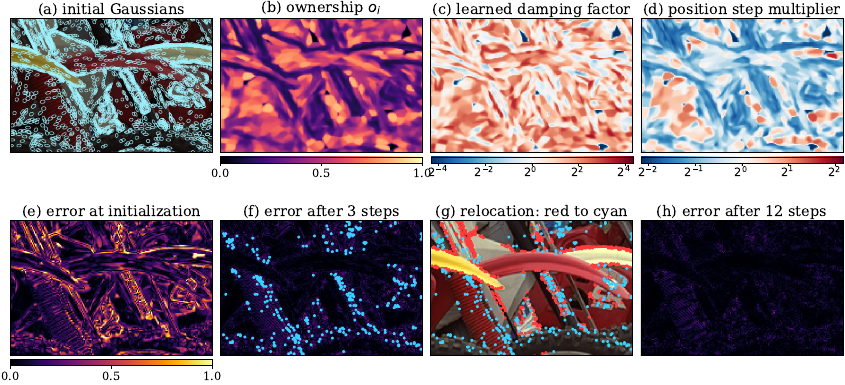}
\caption{Inside a 12-step \ours{} fit of \emph{kodim05} (enlarged region, 30k Gaussians). Top: the first step. (a)~The
initial Gaussians (one-sigma ellipses). (b)~Their ownership $o_i$, (c)~the factor $e^{3\tanh z_{i,0}}$ by which the
network changes their damping, and (d)~the step multiplier of their position, each rendered by replacing the colors
of the Gaussians with the quantity. Bottom: the relocation. (e)~Absolute error, summed over the color channels, of
the initialization and (f)~after three steps, with the new positions of the relocated Gaussians in cyan; (g)~the
relocated Gaussians before (red) and after the move; (h)~the error after the twelve steps.}
\label{fig:inside}
\end{figure*}

Fig.~\ref{fig:inside} opens one fit, and we quantify what it shows at the first step of all 24 Kodak fits. Overlap is
the rule, not the exception: the median Gaussian owns 24\% of its pixels, and 82\% of the Gaussians own less than
half (Fig.~\ref{fig:inside}b). The learned outputs follow this structure without being a function of it. The step
multiplier of the position grows with the ownership (Spearman correlation 0.66): Gaussians with $o_i<0.2$ have their
position steps shortened by a further factor of 0.33 (median), and those with $o_i>0.6$ lengthened by 1.35. The
linear ownership scaling thus under-corrects the overshoot where many Gaussians overlap and over-corrects it where a
Gaussian is nearly alone, and the network learns the missing nonlinearity. For a nearly alone Gaussian there is a
second reason: by~\eqref{eq:contrast} its geometric block is small, so that the regularization $\mu\bar D$, an
average over all Gaussians, shortens its step, which the longer steps compensate. Across parameters, the median multiplier
is 1.40 for the colors, on which the rendering depends linearly, 0.84 for the scales, and 0.43 for the rotation,
which is poorly determined for nearly isotropic Gaussians. The damping is raised by a median factor of 2.5 at the
first step, but with a wide spread, from 0.41 to 8.6 between the 10th and 90th percentiles: the network trusts the
Gauss--Newton model of some Gaussians more than analytic LM does and that of others much less, which a single
damping rule cannot express.

The bottom row shows the relocation. After three steps, the remaining error is concentrated on thin structures, the
spokes and the edges of the fenders. The 6000 Gaussians of least coverage are small Gaussians squeezed between
larger neighbors (over the Kodak fits, their median area is 0.39 times and their median ownership half that of the
others); they move to these structures, and after the remaining nine steps the mean error in the enlarged region
falls from 0.073 to 0.041.

\subsection{More Steps and Convergence}
\label{sec:long}
\begin{figure}[!t]
\centering
\includegraphics[width=\columnwidth]{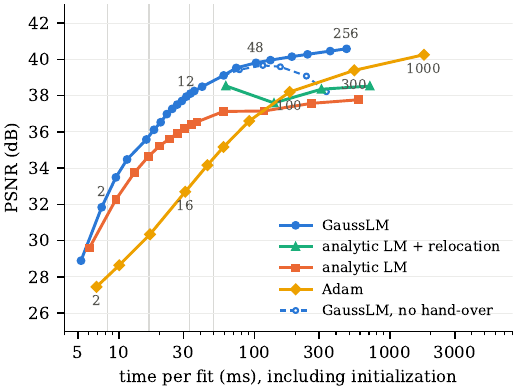}
\caption{PSNR on Kodak ($768\times512$, 30k Gaussians, RTX~4090) against the fitting time on a logarithmic axis;
numbers next to the markers give steps or iterations. \ours{} was trained for at most 12 steps and hands over to
analytic LM after 24 steps; the dashed curve continues the learned steps instead. Adam uses the same rasterizer,
initialization, and gradient kernel.}
\label{fig:long}
\end{figure}

Fig.~\ref{fig:long} follows the fits beyond the real-time budgets. The network was trained for horizons of at most
twelve steps, and if it keeps making all steps, the fit improves up to 48 steps (39.67~dB) and then degrades, to
38.22~dB after 128 steps: its damping and step multipliers are not calibrated for the small residuals of a long fit.
We therefore let a fit of more than $H$ steps make $H$ learned steps, with the step features and the relocation of an
$H$-step fit, and continue with analytic LM from the learned state and damping. On the DIV2K validation crops, $H=24$
was best among $\{12,16,24\}$: it leaves every fit of up to 24 steps unchanged and improves all longer ones. With this
hand-over, the fit improves monotonically on Kodak, to 39.81~dB after 48 steps (0.10~s), 40.28~dB after 128 steps
(0.25~s), and 40.58~dB after 256 steps (0.48~s). Adam, with an iteration time of 1.8~ms and the learning rate selected
on DIV2K for each iteration count, reaches 39.39~dB after 300 iterations (0.55~s) and 40.26~dB after 1000 (1.8~s):
\ours{} attains the quality of 1000 Adam iterations seven times faster. Analytic LM alone converges slowly, from
36.18~dB after 16 to 37.77~dB after 256 steps; with relocation it reaches 38.54~dB after 32 steps but fluctuates later.

\subsection{Gaussian Budget, Resolution, and GPU}
\label{sec:scaling}
\begin{table}[!t]
\caption{Gaussian budget (Kodak, $512\times512$ crops) and resolution (CLIC, 250 images, budget proportional to the
pixel count) on an RTX~4090: PSNR (dB) at equal time, steps in parentheses. A dash marks a budget beyond the
largest number of steps evaluated for that entry.}
\label{tab:scaling}
\centering
\footnotesize
\setlength{\tabcolsep}{3.5pt}
\begin{tabular}{llccc}
\toprule
Setting & Method & 16.7~ms & 33.3~ms & 50~ms\\
\midrule
\multirow{2}{*}{10k} & analytic LM & 31.51 (8) & 32.84 (16) & --\\
 & \ours & \textbf{32.54} (6) & \textbf{34.08} (12) & \textbf{35.18} (24)\\
\multirow{2}{*}{20k} & analytic LM & 34.40 (8) & 35.97 (16) & --\\
 & \ours & \textbf{35.85} (6) & \textbf{37.65} (12) & \textbf{38.19} (16)\\
\multirow{2}{*}{50k} & analytic LM & 39.30 (8) & 41.39 (16) & --\\
 & \ours & \textbf{40.32} (5) & \textbf{43.36} (12) & \textbf{43.97} (16)\\
\multirow{2}{*}{100k} & analytic LM & 39.82 (4) & 44.05 (8) & 46.71 (16)\\
 & \ours & \textbf{42.16} (4) & \textbf{46.49} (8) & \textbf{48.46} (12)\\
\midrule
$1024^2$, 120k & \ours & -- & 40.01 (4) & 42.78 (8)\\
$1280\times720$, 105k & \ours & -- & 41.78 (6) & 42.79 (8)\\
$1920\times1080$, 237k & \ours & -- & 36.79 (2) & 41.91 (4)\\
\bottomrule
\end{tabular}
\end{table}

\emph{Gaussian budget.} The network was trained with 30k Gaussians only. Table~\ref{tab:scaling} shows that it
transfers to budgets from 10k to 100k, and that its advantage over analytic LM grows with the budget, from 1.2~dB
at 10k to 2.4~dB at 100k at 30 frames per second. Denser Gaussians overlap more, and we attribute the growing gain to
the learned damping and step multipliers compensating the block-diagonal approximation better than the ownership
scaling alone. With 100k
Gaussians, \ours{} reaches 46.5~dB at 30 frames per second. The one exception is the 8.3~ms budget at 100k, where two
steps of \ours{} take 9.4~ms and only one step fits (32.82~dB, against 35.35~dB for two analytic steps).

\emph{Resolution.} On CLIC at higher resolutions, with the Gaussian budget scaled with the pixel count, the time of a
step grows roughly with the number of pixels. At 30 frames per second, \ours{} fits four steps at $1024\times1024$
(40.0~dB), six at 720p (41.8~dB), and two at 1080p (36.8~dB); at 20 frames per second, all three reach 41.9 to 42.8~dB,
and with 0.1~s all three exceed 44~dB. The network, trained at $512\times512$, needs no change for these sizes.

\emph{Graphics card.} On an RTX~3060 (Kodak, $768\times512$, 30k Gaussians), a fit is 1.8 to 2.7 times slower than on
the RTX~4090, the factor growing with the number of steps: two steps take 15.8~ms (31.85~dB) and twelve take 84.8~ms (37.95~dB). At 30 frames per second, four
steps fit into the budget and give 34.49~dB, against 33.76~dB for analytic LM; at 20 frames per
second, \ours{} reaches 36.13~dB. The PSNR at a given number of steps is the same on both cards to within 0.01~dB.

\subsection{Where the Time Goes}
\label{sec:latency}
\begin{table}[!t]
\caption{Stage times (ms) of a \ours{} fit on Kodak ($768\times512$, 30k Gaussians, RTX~4090). Every stage is bracketed
by CUDA synchronizations, so the stages add up to more than the unsynchronized end-to-end time in the last row.}
\label{tab:latency}
\centering
\footnotesize
\begin{tabular}{lccc}
\toprule
Stage & 2 steps & 5 steps & 12 steps\\
\midrule
initialization & 1.46 & 1.31 & 1.35\\
block pass (render, $g$, $B$, ownership) & 4.19 & 9.31 & 22.57\\
learned transition (features, MLP, solve) & 1.92 & 4.22 & 10.28\\
relocation & -- & 2.68 & 2.71\\
final rendering & 1.43 & 1.36 & 1.37\\
\midrule
end to end, unsynchronized & 7.22 & 15.97 & 31.60\\
\bottomrule
\end{tabular}
\end{table}

Table~\ref{tab:latency} breaks a fit down into its stages. The block pass, which renders the image and accumulates
the gradient, the 36 block entries, and the ownership of every Gaussian, takes about 1.9~ms per step and dominates;
the learned transition, which builds the features, runs the network in half precision, solves the damped systems,
and applies the update, takes about 0.86~ms per step. Initialization and final rendering together cost about 2.8~ms
regardless of the number of steps, and the single relocation 2.7~ms. The Intel images at $512\times512$ give nearly
the same times (31.1~ms for 13 steps), since the cost depends mainly on the number of Gaussians and the pixels they
cover. Faster block accumulation would therefore benefit the method most.

\section{Conclusion}
\label{sec:conclusion}
\ours{} shows that the fitting of a 2D Gaussian image does not have to be a choice between slow first-order
optimization and a fixed feed-forward prediction. The rasterizer's locality makes the exact Gauss--Newton block of
every Gaussian cheap, the ownership scaling makes the block-Jacobi step usable on overlapping Gaussians, and a small
learned correction of damping and step length turns it into a fitting method that reaches high fidelity within the
frame time of live video and, handing over to analytic steps, keeps improving when given more time.

\emph{Limitations.} The blocks ignore the coupling between Gaussians and the change of top-$K$ sets during a step,
so that the iteration needs damping and does not converge quadratically; a coupled solve over neighboring Gaussians
might help in the long run, but our attempts with a joint color solve gained little. The network was trained for
at most twelve steps; it serves fits of up to 24 steps, and longer fits continue with analytic LM, which converges
slowly, so that training with longer horizons might improve long fits further. The timing depends on the rasterizer and on the
GPU: on an RTX~3060, a fit takes 1.8 to 2.7 times as long. The method fits one
image at a time and does not use previous frames of a video. Its network was trained at $512\times512$ and 30k
Gaussians; it transfers to other sizes and budgets in our tests, but very different content, such as text or line
art, may need fine-tuning.

\emph{Outlook.} Because a fit is a few dozen milliseconds and starts from any state, \ours{} can serve as the
per-frame engine of streaming representations that persist Gaussians across frames, and the exact blocks provide the
curvature that rate--distortion optimization of Gaussian codecs needs.

\bibliographystyle{IEEEtran}
\bibliography{refs}

\begin{IEEEbiography}[{\includegraphics[width=1in,height=1.25in,clip,keepaspectratio]{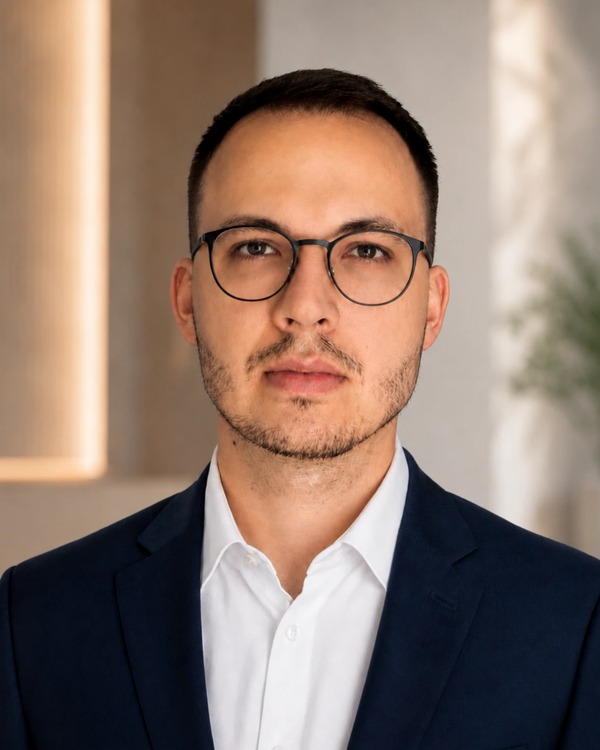}}]{\v{S}imon Tibensk\'{y}}
received the M.S. degree in telecommunications in 2021 and the Ph.D. degree in telecommunications from the Faculty of
Electrical Engineering and Information Technology, Slovak University of Technology in Bratislava, Slovakia. He is a
Research Assistant with the Institute of Multimedia Information and Communication Technologies of the same
university. His research interests include Gaussian splatting, explicit representations of images and scenes, 2D and
3D computer vision, photogrammetry, and real-time reconstruction. His work focuses on the quality, efficiency, and
robustness of Gaussian representations of static and dynamic visual data.
\end{IEEEbiography}

\begin{IEEEbiography}[{\includegraphics[width=1in,height=1.25in,clip,keepaspectratio]{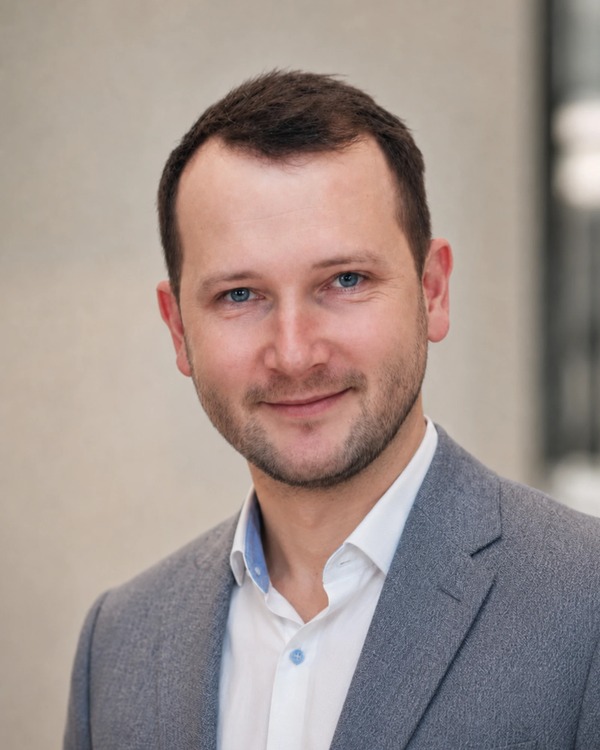}}]{Marek Van\v{c}o}
is a Research Scientist with the Slovak University of Technology in Bratislava, Slovakia. His research interests
include machine learning, large language models, natural language processing, semantic text analysis, and
intelligent information retrieval. His work covers transformer architectures and the development of machine learning
methods for information processing systems.
\end{IEEEbiography}

\begin{IEEEbiography}[{\includegraphics[width=1in,height=1.25in,clip,keepaspectratio]{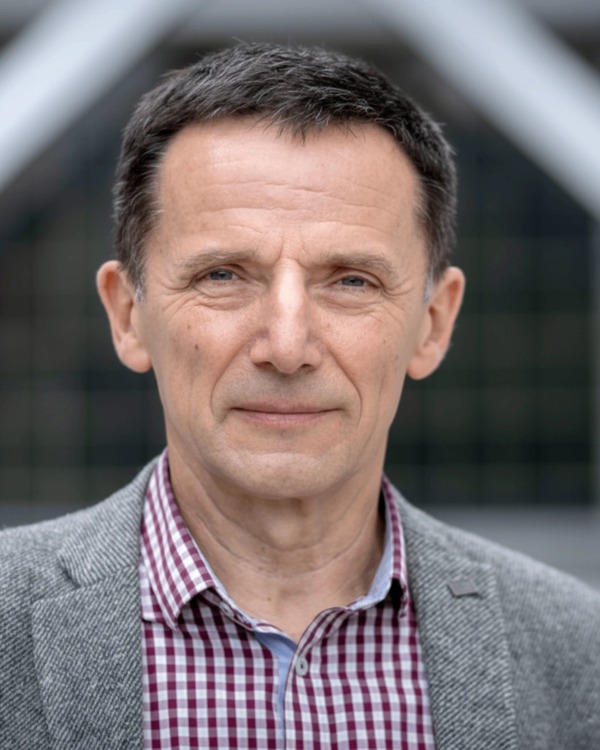}}]{Gregor Rozinaj}
is a Professor with the Slovak University of Technology in Bratislava, Slovakia, where he founded the Multimedia
Communications Laboratory. His research interests include telecommunications, multimedia systems, signal processing,
artificial intelligence, computer vision, telepresence, and 3D imaging. He has authored or coauthored more than 400
scientific publications and has taken part in numerous international research collaborations.
\end{IEEEbiography}

\begin{IEEEbiography}[{\includegraphics[width=1in,height=1.25in,clip,keepaspectratio]{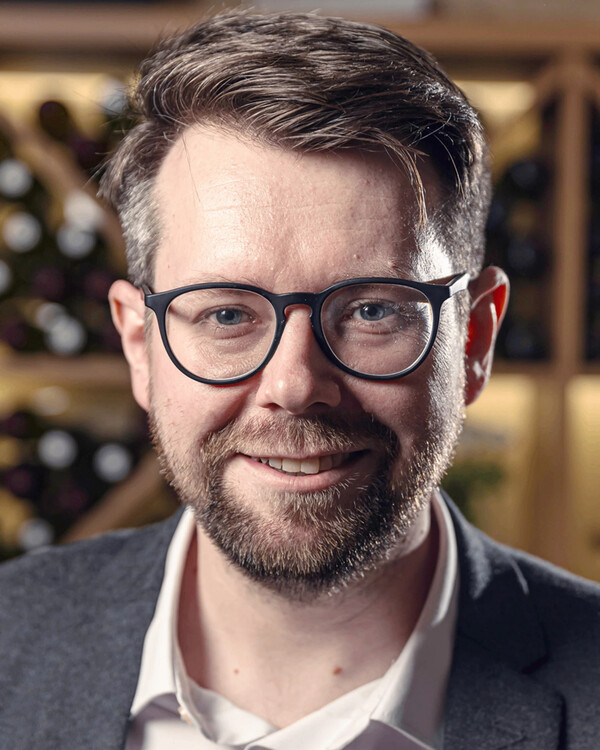}}]{Ivan Min\'{a}rik}
was born in 1985. He received the B.S. and M.S. degrees in telecommunications from the Slovak University of
Technology in Bratislava, Slovakia, in 2009 and 2011, respectively, where he is currently pursuing the Ph.D. degree in
telecommunications. He is a Tutor and Research Assistant with the Institute of Multimedia Information and
Communication Technologies of the same university. His research interests include audio and video processing and
compression, spatial imaging, 3D modeling with emphasis on photogrammetry and structure-from-motion methods,
human--computer interfaces for advanced multimedia, user experience design, hybrid communication systems, and
intelligent households.
\end{IEEEbiography}

\begin{IEEEbiography}[{\includegraphics[width=1in,height=1.25in,clip,keepaspectratio]{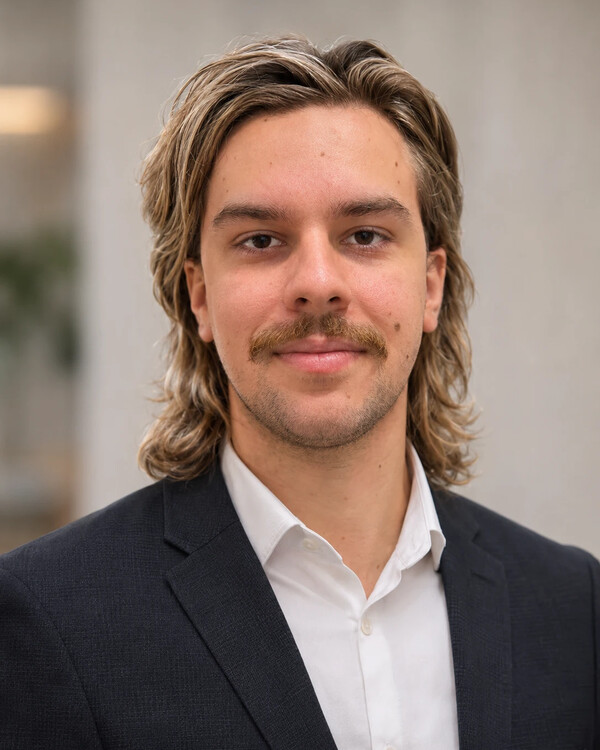}}]{J\'{a}n Fridrich}
received the B.Sc. and M.Sc. degrees in audio engineering from the Brno University of Technology, Brno, Czech
Republic, in 2024 and 2026, respectively. He is currently pursuing the Ph.D. degree with the Slovak University of
Technology in Bratislava, Slovakia. His research interests include time--frequency analysis, vision transformers, and
signal compression and reconstruction.
\end{IEEEbiography}

\end{document}